%% file: main.tex
\documentclass[letterpaper, 10pt, conference]{ieeeconf}

\IEEEoverridecommandlockouts  

\usepackage{comment}
\usepackage{amsmath}

\usepackage{graphicx}
\usepackage{rotating}
\usepackage{float}
\usepackage{mathrsfs}
\usepackage{amssymb}
\usepackage{autobreak}
\usepackage{mathtools}
\usepackage{wrapfig}
\usepackage{bbm}
\usepackage{algorithm}
\usepackage{graphicx, subcaption}
\usepackage{makecell}
\usepackage{booktabs}
\usepackage[svgnames]{xcolor}
\usepackage[normalem]{ulem} 
\usepackage{gensymb}
\usepackage{tabularx}

\usepackage[left=0.75in, right=0.75in, top=0.75in, bottom=0.78in]{geometry}

\usepackage[]{algpseudocode}

\usepackage{lipsum}
\usepackage{outlines}
\usepackage{blindtext}
\usepackage{multicol}
\usepackage{tikz}
\usetikzlibrary{shapes,backgrounds}
\usepackage{array}
\usepackage{wrapfig}
\usepackage{thmtools} 
\usepackage{thm-restate}
\usepackage{epsfig} 
\usepackage{amsmath} 
\usepackage{algorithm}
\usepackage[]{algpseudocode}
\usepackage{tablefootnote}
\usepackage{multirow}
\usepackage{listings}

\def\ie{\emph{i.e.,}}
\def\eg{\emph{e.g.,}}
\def\etal{\emph{et al.}}

\usepackage{glossaries-extra}
\setabbreviationstyle[acronym]{long-short}
\glssetcategoryattribute{acronym}{nohyper}{true}

\newacronym{slam}{SLAM}{Simultaneous Localization and Mapping}
\newacronym{ba}{BA}{Bundle Adjustment}
\newacronym{sfm}{SfM}{Structure from Motion}
\newacronym{pgo}{PGO}{Pose-Graph Optimization}
\newacronym{vpr}{VPR}{Visual Place Recognition}
\newacronym{sgd}{SGD}{Stochastic Gradient Descent}
\newacronym{ils}{ILS}{Iterative Least-Squares}
\newacronym{gn}{GN}{Gauss-Newton}
\newacronym{lm}{LM}{Levenberg-Marquardt}
\newacronym{sdp}{SDP}{Semi-Definite Programming}
\newacronym{vo}{VO}{Visual Odometry}
\newacronym{vio}{VIO}{Visual-Inertial Odometry}
\newacronym{imu}{IMU}{Inertial Measurement Units}
\newacronym{pnp}{PnP}{Perspective-n-Point}
\newacronym{dof}{DoF}{Degrees of Freedom}
\newacronym{ar}{AR}{Augmented Reality}
\newacronym{sota}{SOTA}{state-of-the-art}
\newacronym{rpr}{RPR}{Relative Pose Regression}
\newacronym{tsdf}{TSDF}{Truncated Signed Distance Field}
\newacronym{esdf}{ESDF}{Euclidean Signed Distance Field}
\newacronym{gvd}{GVD}{Generalized Voronoi Diagram}
\newacronym{gnc}{GNC}{Graduated Non-Convexity}
\newacronym{gcnn}{GCNN}{Graph Convolutional Neural Network}
\newacronym{llm}{LLM}{Large Language Model}
\newacronym{vlm}{VLM}{Vision Language Model}
\newacronym{mlp}{MLP}{Multi Layer Perceptron}
\newacronym{usd}{USD}{Universal Scene Description}
\newacronym{iou}{IoU}{Intersection over Union}
\newacronym{afm}{AFM}{Adaptive Fusion Module}
\newacronym{urdf}{URDF}{Unified Robot Description Format}
\newacronym{film}{FiLM}{Feature-wise Linear Modulation}
\newacronym{fpr}{FPR}{False Positive Rate}

\newcommand{\datasetname}{SynREACH}
\newcommand{\mypar}[1]{\noindent\textbf{#1}.}

\usepackage{etoolbox}
\AtBeginEnvironment{algorithmic}{\everymath{\small}}

\def\llm{\gls{llm}}

\def\mlp{\gls{mlp}}
\def\usd{\gls{usd}}
\def\iou{\gls{iou}}
\def\afm{\gls{afm}}
\def\urdf{\gls{urdf}}

\def\fpr{\gls{fpr}}

\definecolor{revisionColor}{HTML}{FF0000}
\definecolor{backcolour}{rgb}{0.95,0.95,0.92}

\lstdefinestyle{ieeeprompt}{
  basicstyle=\ttfamily\small,
  breaklines=true,
  columns=fixed
  columns=fullflexible,
  backgroundcolor=\color{backcolour}
}

\title{\LARGE \bf SynREACH: A Synthetic Dataset and Benchmark for Embodiment-Conditioned Motion-Inducing Contactability}

\author{Chiel de Dood$^{1,2}$ \qquad Albert Gassol Puigjaner$^{1}$ \qquad Kostas Alexis$^{1}$\\
\normalsize$^1$Autonomous Robots Lab, NTNU \qquad $^2$TU Delft
\thanks{This work was supported in part by the Research Council of Norway under Grant NCEI (No. 357451) and in part by the European Commission under the Horizon Europe Programme through Grant SYNERGISE (No. 101121321).
}
}

\definecolor{lightblue}{rgb}{0.12,0.49,0.85}
\usepackage[colorlinks=true,linkcolor=black,citecolor=blue,urlcolor=blue]{hyperref} 
\usepackage[capitalise]{cleveref}

\begin{document}

\maketitle

\begin{abstract}
The regions of an object that a robot can physically interact with in order to induce motion depend on the robot's morphology, kinematics and configuration. However, existing 3D affordance datasets describe object interaction regions without considering embodiment-specific differences. To overcome this limitation, we introduce \datasetname{}, a synthetic dataset for embodiment-conditioned motion-inducing contactability of objects, generated through large-scale robot-object contact simulations in Isaac Sim and Isaac Lab. \datasetname{} records interactions between 385 objects and four different robot embodiments: ANYmal-C, Ridgeback-Franka, Unitree H1 and Clearpath Jackal. The dataset associates object surface contacts that induce motion with the robot body parts that generated them, and includes robot and object states to compute the induced object motion. Additionally, we process the raw contact data to provide per-point labels indicating which robot body part can contact them and the resulting object translation and rotation directions. Finally, we introduce a benchmark for predicting these embodiment-conditioned motion-inducing contact maps from object geometry and robot embodiment, comparing multiple architectures and embodiment representations. Across the benchmark, the models achieve up to 0.650 mask \iou~and 0.710 body-part classification accuracy, showing that embodiment-conditioned motion-inducing contactability can be learned from synthetic interaction data.
\end{abstract}

\vspace{0.1cm}
\noindent {\small {\bf Dataset}: \href{https://huggingface.co/datasets/ntnu-arl/synreach}{https://huggingface.co/datasets/ntnu-arl/synreach}}

\noindent {\small {\bf Code}: \href{https://github.com/ntnu-arl/synreach}{https://github.com/ntnu-arl/synreach}}



\setlength{\textfloatsep}{5pt}

\input{01_introduction}
\input{02_related_work}
\input{03_dataset}

\input{04_dataset_eval}
\input{05_benchmark}

\input{06_conclusions}

\bibliographystyle{IEEEtran}
\bibliography{IEEEabrv, bib_short2}

\end{document}

%% file: 01_introduction.tex
\glsresetall
\section{Introduction}

A robot's ability to physically interact with an object to induce a motion depends not only on the object itself, but also on the robot's morphology and physical capabilities. Differences in embodiment and kinematics determine which parts of an object are contactable and which contacts can induce motion on the object. This closely relates to the definition of affordance introduced by Gibson~\cite{gibson_ecological_1979}: the set of actions available to an agent depends on both the environment and the agent itself. In robotics, affordance prediction is commonly used to identify object regions associated with actions such as grasping, lifting, or pouring. Most existing methods, however, infer affordance regions from object geometry, imagery, and task semantics, without explicitly considering the morphology of the acting robot~\cite{deng_3d_2021,nguyen_open-vocabulary_2023,li_laso_2024}. Early work focused on 2D images~\cite{myers_affordance_2015,nguyen_detecting_2016}, while later methods moved to 3D point clouds to better capture object geometry~\cite{nguyen_open-vocabulary_2023}. Recent approaches incorporate language features~\cite{li_laso_2024,lee_affogato_2025}, visual foundation model embeddings, or \llm~reasoning~\cite{chu_3d-affordancellm_2025,yu_seqafford_2025,liu_pavlm_2025}, yet the acting embodiment is still not explicitly used as a conditioning signal.

Beyond affordance prediction, embodiment conditioning has become important in robot learning. Recent work has incorporated robot morphology into learned policies, either by training a single policy from demonstrations collected across multiple robots~\cite{open_x_embodiment_rt_x_2023} or by explicitly encoding morphology to condition the policy~\cite{gupta_metamorph_2022,trabucco_anymorph_2022}. These methods use embodiment to determine how the robot should act, but they do not model which parts of an object are physically reachable by a given robot. This embodiment-dependent object contactability is precisely the gap our work addresses.

\begin{figure}[t]
    \centering
    \includegraphics[width=\linewidth]{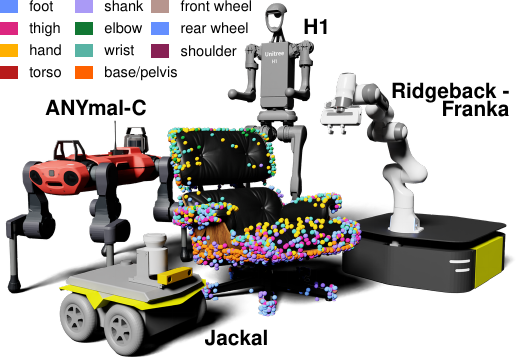}
    \caption{The \datasetname{} dataset consists of synthetic motion-inducing contact data for four robots of distinct morphology: ANYmal-C, Unitree H1, Clearpath Jackal and Ridgeback-Franka. Contact points are downsampled for visualization purposes from raw contact data on different embodiments.}
    \label{fig:three_bots}
    \vspace{-.5em}
\end{figure}

In this work, we propose making embodiment an explicit conditioning variable for motion-inducing object contactability prediction. We construct \datasetname{}, a synthetic dataset that records simulated interactions. Based on gathered contacts, it reveals which regions of an object can be physically contacted by a given robot morphology, which body parts make contact, and the induced object motion. Collecting this data with real-world robots would require many interaction trials, a process that does not scale across objects and embodiments. We therefore generate the data in simulation using Isaac Sim~\cite{NVIDIA_Isaac_Sim} and Isaac Lab~\cite{mittal2025isaaclab}, where contacts and the corresponding robot and object states can be recorded automatically and at scale. As shown in~\cref{fig:three_bots}, \datasetname{} includes object contacts with four morphologically diverse robots: ANYmal-C, Ridgeback-Franka, Unitree H1 and Clearpath Jackal.

Using this data, we formulate an embodiment-conditioned contact prediction task: given an object geometry and a robot embodiment, we aim to predict motion-inducing contact points, their contacting body parts and the object motions. We benchmark several models on this task using \datasetname{}, comparing how different models and embodiment representations predict the contact maps and object motions.

The main contributions of this work are:
\begin{itemize}
    \item We introduce \datasetname{}, a synthetic dataset for embodiment-conditioned motion-inducing object contactability, containing $1540$ robot-object interaction samples from 385 objects and 4 different robots. The dataset provides both raw contacts and annotated object point clouds, including motion-inducing body-part contactability masks and induced motion directions.

    \item We propose a benchmark of embodiment-conditioned motion-inducing contact prediction models from object geometry and robot embodiment. We compare multiple embodiment representations, including natural-language descriptions, learned embeddings, and kinematic descriptions. We evaluate the models' ability to predict motion-inducing contact regions, their contacting body parts and the motions produced by the contacts.
\end{itemize}

In the remainder of this paper, we first review related work in~\cref{sec:related_work}, followed by our task definition in~\cref{sec:task_definition}. We then introduce our dataset in~\cref{sec:dataset}, its evaluation in~\cref{sec:dataset_eval} and our benchmark of models in~\cref{sec:model}. Conclusions are drawn in~\cref{sec:conclusions}.

%% file: 02_related_work.tex
\vspace{-.25em}
\section{Related Work}
\label{sec:related_work}

Existing 3D affordance methods predict interaction regions from object geometry or task semantics, but typically do not account for the morphology of the acting robot. Embodiment-aware robot learning methods use robot morphology to condition manipulation policies, but do not explicitly identify which parts of an object a robot or body part can physically reach~\cite{Doshi24-crossformer,gupta_metamorph_2022}. Our work focuses on predicting embodiment-conditioned motion-inducing contactability and the object motion caused by contact. We review both lines of work, as they provide the main context for our formulation.

\mypar{3D Affordance Datasets and Detection}
3D AffordanceNet~\cite{deng_3d_2021} introduced one of the first large-scale 3D affordance datasets, with per-point annotations over 23 object categories and 18 affordance classes. It also showed that PointNet++~\cite{qi_pointnet_2017} provides a strong backbone for affordance prediction from point clouds. Later works moved toward open-vocabulary affordance prediction by conditioning point features on language embeddings. OpenAD~\cite{nguyen_open-vocabulary_2023} aligns point and text embeddings, while Vo \etal~\cite{vo_open-vocabulary_2023} introduce a teacher-student distillation framework and a text-to-point correlation. The LASO dataset~\cite{li_laso_2024} extends the idea of open-vocabulary affordances with natural-language queries paired with 3D point cloud affordance regions, while Affogato~\cite{lee_affogato_2025} presents an automated data generation pipeline to gather 750k natural-language interaction queries and their corresponding 3D heatmaps. More recent methods~\cite{chu_3d-affordancellm_2025,yu_seqafford_2025,liu_pavlm_2025} use \llm~reasoning for 3D affordance prediction, leverage 2D foundation models~\cite{lu_geal_2024}, or use imagery data from videos containing object interactions~\cite{wang_videoafford_2026}. However, none of these methods explicitly condition on the acting agent's physical capabilities.

\mypar{Agent-Aware Affordance Prediction}
Most 3D affordance methods and datasets define interaction regions independently of the morphology of the acting agent. An exception is Schiavi \etal~\cite{10160747}, which conditions affordance estimation on the agent's full embodiment rather than end-effector geometry alone. Their results demonstrate that using the full agent embodiment can improve interaction performance compared with embodiment-agnostic affordance estimators. However, their formulation uses a single manipulator and a specific closed-loop interaction controller. Our formulation differs in both scope and representation. Rather than estimating affordances for a single embodiment, we target the motion-inducing contactability of objects across four different robot morphologies. We represent this on the object surface, associating each point with the robot body parts that can reach it and with the induced object motion.

\mypar{Embodiment-Conditioned Manipulation}
Embodiment conditioning has been leveraged in the robot learning literature, where morphology is used as an explicit input to a policy. Open X-Embodiment~\cite{open_x_embodiment_rt_x_2023} used demonstrations from 22 robots to train a single policy that implicitly accounts for embodiment differences. MetaMorph~\cite{gupta_metamorph_2022} represents a robot as a set of joint and limb tokens so that one transformer-based policy can generalize across many embodiments, and AnyMorph~\cite{trabucco_anymorph_2022} infers such a description automatically. In all these methods, the embodiment is used to implicitly or explicitly condition the robot's actions. Instead, we aim to predict per-point motion-inducing object contactability using embodiment conditioning.

%% file: 03_dataset.tex
\begin{table*}[t]
\centering
\scriptsize
\setlength{\tabcolsep}{8pt}
\begin{tabular}{@{}lll@{}}
\toprule
\textbf{Stage} & \textbf{Design choice} & \textbf{\datasetname{} setting} \\
\midrule

Dataset & Embodiments & ANYmal-C, Unitree H1, Ridgeback-Franka, Clearpath Jackal \\
& Size & 385 objects, 6 categories, 1540 object-embodiment samples \\
& Object setup & Rigid objects on the ground plane \\
& Shared set of body-part classes & $\mathcal{C} = \{$foot, shank, thigh, base, hand, wrist, torso, \\
& & $\quad\quad$ pelvis, elbow, shoulder, wheel front, wheel rear$\}$ \\

\midrule

Simulation & Motion generation & Random joint/wheel motion; locomotion added for legged robots \\
& Object placement & Sampled inside robot-specific reachable regions \\
& Contact logging & $\mathcal{R}_{\mathcal{D}}$: Object-robot pair contact positions, contacting robot links, forces, robot and object states \\

\midrule

Contact targets & Furniture & 100k contacts per robot-object pair \\
& Lamps / Sculptures / Kitchen / Tableware / Tools & 50k contacts each per robot-object pair \\

\midrule

Processing & Object representation & $\mathcal{P}$: Surface point cloud with normals\\
& Contact aggregation & $\mathcal{M}$: Raw contacts mapped to nearby surface points and filtered\\
& Motion annotation & $\boldsymbol{\Phi}$: Translation and rotation-axis directions per point with positive contact mask\\

\midrule

Output
& Annotation & $\mathcal{O}_{\mathcal D}=(\mathcal{P},\mathcal{M},\boldsymbol{\Phi})$ \\
& Released data & Raw contacts $\mathcal{R}_{\mathcal{D}}$ + processed object point cloud annotations $\mathcal{O}_{\mathcal{D}}$ \\
\bottomrule
\end{tabular}
\caption{Summary of the \datasetname{} generation pipeline and dataset configuration.}
\vspace{-5ex}
\label{tab:dataset_summary}
\end{table*}

\section{Task Definition}\label{sec:task_definition}
We target embodiment-conditioned motion-inducing object contactability. The goal is for \datasetname{} to represent how this contactability changes with the embodiment. For each object-robot pair, the object is represented as a point cloud $\mathcal{P}$, augmented with surface normals
\begin{equation}
    \mathcal{P} = \{(\mathbf{p}_i,\mathbf{n}_i)\}_{i=1}^{N},
    \label{eq:pointcloud}
\end{equation}
where $\mathbf{p}_i\in\mathbb{R}^3$ and $\mathbf{n}_i\in\mathbb{R}^3$ are the position and surface normal of point $i$. The sample is associated with an embodiment $\mathcal{D}$ and a set of body-part classes $\mathcal{C}$. These body-part classes, shown in~\cref{tab:dataset_summary}, are shared across all embodiments. Similar body-parts from different robots are mapped to the same class, \eg~the feet of ANYmal-C and Unitree H1 are both assigned to the ``foot'' class.

For each body-part class $c \in \mathcal{C}$, we define a binary motion-inducing contact mask
\begin{equation}
\mathbf{m}_c = \{0,1\}^{N}, \quad \mathcal{M} = \{\mathbf{m}_c\}_{\forall c \in \mathcal{C}},
\label{eq:mask}
\end{equation}
where $\mathbf{m}_c(i)=1$ indicates that there exists at least one observed contact of body-part $c$ that caused a displacement near point $i$ larger than $d_{\min}=1\,cm$, using the interaction procedure of Section~\ref{subsec:Data collection}. Note that several body parts can contact the same point.

For each object point and body-part pair, we store the motion induced on the object,
\begin{equation}
\boldsymbol{\phi}_{i,c}
=
\{\Delta\mathbf{t}_{i,c},\mathbf{a}_{i,c}\} \in \boldsymbol{\Phi},
\label{eq:motion}
\end{equation}
where $\Delta\mathbf{t}_{i,c}\in\mathbb{R}^3$ is the object's center translation direction and $\mathbf{a}_{i,c}\in\mathbb{R}^3$ is the rotation-axis direction caused by the contact. If the point $i$ does not contain a motion-inducing contact with body-part $c$, we set $\Delta\mathbf{t}_{i,c}=\mathbf{0}, \mathbf{a}_{i,c}=\mathbf{0}$. For positive point--body-part pairs, we store unit translation and rotation directions, avoiding motion magnitude and force, which depend on additional dynamics such as mass and inertia, among others.

The dataset annotation for an object-embodiment pair is
\begin{equation}
\mathcal{O}_{\mathcal{D}} = (\mathcal{P},\mathcal{M},\boldsymbol{\Phi}).
\label{eq:contact}
\end{equation}

The same object can have different contact maps and induced motions depending on the robot embodiment. 

Since the contact masks $\mathcal{M}$ are independent, more than one body-part class can be valid at the same surface point. For the benchmark, we assign each contacted point $i$ a dominant body-part label $z_i\in\{1,\ldots,|\mathcal{C}|+1\}$ ($\mathcal{Z} = \{z_i\}_{i=1}^{N}$), defined as the body part with the most contact points near point $i$. A ``background'' class is added for object points without nearby contacts.

\section{The \datasetname{} dataset}\label{sec:dataset}

\datasetname{} is generated by simulating contacts between objects and four different robot embodiments in Isaac Sim~\cite{NVIDIA_Isaac_Sim}. For each object-robot pair, we first collect a set of $K$ raw contacts using Isaac Lab~\cite{mittal2025isaaclab}, denoted by $\mathcal{R}_{\mathcal D} = \{\mathbf{r}_k\}_{k=1}^{K}$, where each contact record is
\begin{equation}
    \mathbf{r}_k =\left(\mathbf{x}_k, \mathcal{B}_k, \mathbf{F}_k, \mathbf{S}^{O}_k, \mathbf{S}^{R}_k\right).
    \label{eq:raw_contact}
\end{equation}
$\mathbf{x}_k\in\mathbb{R}^3$ is the contact location, $\mathcal{B}_k$ contains the contacting robot body link(s), $\mathbf{F}_k$ is the contact force, $\mathbf{S}^{O}_k$ contains the object state after contact, and $\mathbf{S}^{R}_k$ contains the robot state before and after contact. The control strategy used to generate the contact is stored as metadata.

We then process $\mathcal{R}_{\mathcal D}$ into the object-centric motion-inducing contact representation $\mathcal{O}_{\mathcal D}$ defined in~\cref{sec:task_definition}. We collect data for four different robots: ANYmal-C, Unitree H1, Ridgeback-Franka, and Clearpath Jackal. The dataset contains 385 objects from six object categories, giving 1540 object-embodiment samples in total, as shown in~\cref{tab:dataset_summary}. Both the raw contact records $\mathcal{R}_{\mathcal D}$ and the processed annotations $\mathcal{O}_{\mathcal D}$ are kept in the dataset.

\begin{figure}[t!]
    \centering
    \includegraphics[width=1.0\linewidth]{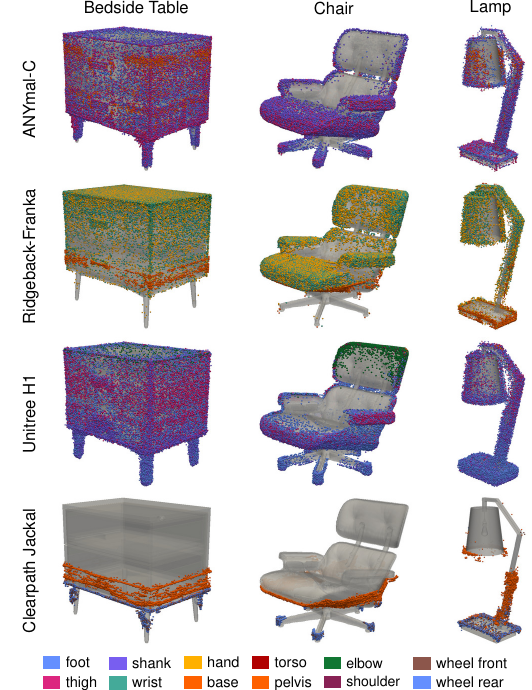}
    \caption{Raw contact points of our four embodiments on selected objects.}
    \label{fig:bevo_contacts}
    \vspace{-1ex}
\end{figure}
\subsection{Data Collection}\label{subsec:Data collection}
\vspace{-0.5ex}
We simulate robot-object interactions using Isaac Sim~\cite{NVIDIA_Isaac_Sim} and Isaac Lab~\cite{mittal2025isaaclab}, which allow many environments to run in parallel. Each environment contains one robot and one object described as \usd~files. The objects are taken from Omniverse and Extwin Synthesis~\cite{extwin_synthesis_explorer}. Since the annotations depend directly on collisions, we manually correct object mass, material parameters, and collision geometry when needed. For geometrically complex objects, we also merge and voxel-remesh components to keep the representation manageable. During simulation, per-material static $\mu_{\mathrm{s}}$ and dynamic $\mu_{\mathrm{d}}$ friction coefficients are averaged with the floor ($\mu_{\mathrm{s}}=1, \mu_{\mathrm{d}}=0.5$) and robot's link-specific friction coefficients to approximate pair-specific friction.

\begin{figure}[t]
    \centering
    \includegraphics[width=\linewidth]{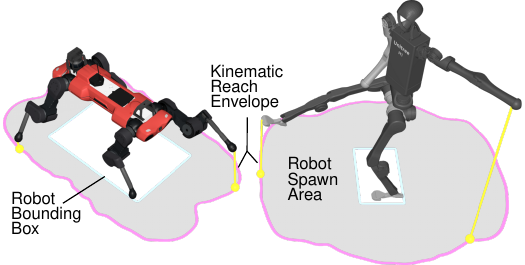}
    \caption{For robots with manipulators/articulations, objects are spawned so their bounding boxes overlap the robot-specific spawn area.}
    \vspace{-1ex}
    \label{fig:spawning}
\end{figure}

\mypar{Simulation} Each robot body part contains a contact sensor that records the position and force of contacts with the object. The object is spawned within a robot-specific reachable region. For ANYmal-C, Unitree H1, and Ridgeback-Franka the region is computed from a top-down kinematic reach envelope obtained by sampling valid joint configurations and measuring their end-effector positions, as shown in~\cref{fig:spawning}. Object poses are sampled within this region using rejection sampling, while avoiding initial overlap between the robot and object. Since the Jackal has no articulations, we approximate its reachable region by expanding its footprint by $1\,m$.

\begin{figure}[t]
    \centering
    \includegraphics[width=1.0\linewidth]{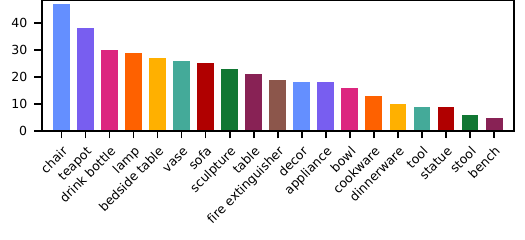}
    \vspace{-4ex}
    \caption{Object (sub)categories featured in \datasetname{}. The y-axis represents the number of different objects per category.}
    \label{fig:object categories}
    \vspace{-1.5ex}
\end{figure}

To generate contacts, we apply random joint velocities to the robot's joints. This approach can be applied to all robots equally, giving broad coverage without biasing the data toward the embodiment with the best manipulation policy. For Ridgeback-Franka, most episodes begin with a stationary base so the arm has time to interact with the object. The base then moves toward the object. A small fraction of episodes start with base motion to still generate base contacts on taller objects where arm contact is most likely to happen before the base starts to move. Random joint motion under-represents the contact capabilities of legged robots, since some kinematic regions require coordinated motions such as locomotion. Therefore, for ANYmal-C and Unitree H1, we collect a set of contacts using off-the-shelf goal-reaching locomotion policies that move the robot toward the object. As shown in \cref{tab:dataset_summary}, these contacts are added to those from random joint motions.

\mypar{Contact Logging} For each object-robot pair, we keep short histories of the contact, object, and robot states at 5\,Hz. For contact $k$ at position $\mathbf{x}_k$, contact force $\mathbf{F}_k$, and object pose and twist $\mathbf{S}^{O}_k$ are stored for the latest $L=5$ steps. Robot pose, twist, joint positions, and joint velocities $\mathbf{S}^{R}_k$ are stored for $2L=10$ steps. After first contact, episodes continue for $L$ additional steps before termination. This gives us the object state after contact, while the longer robot-state buffer also keeps the $L$ steps before contact. We also store the robot and object \usd~names and the robot control strategy used to generate the contact (random velocities or locomotion policies for ANYmal-C and H1). Finally, we transform  all contact locations and object motions into the object reference frame. Examples of raw contacts are shown in~\cref{fig:bevo_contacts}.

\subsection{Processing into Point Cloud Annotations}\label{subsec:data_processing}
The raw contacts $\mathcal{R}_{\mathcal{D}}$ are converted into the normal augmented point cloud annotations $\mathcal{O}_{\mathcal{D}}$ defined in~\cref{sec:task_definition}. The first step is to map robot links to the common set of $\mathcal{C}$ body-part classes. For example, the feet of ANYmal-C and Unitree H1 are both mapped to the ``foot'' class.

Next, we sample the object surface using Poisson-disk sampling~\cite{Yuksel2015} at 3000 points per $\mathrm{m^2}$ clipped to $[2048,15000]$ points, producing an average point distance of 0.$009\mathrm{m}$. The lower bound is sufficient to represent small geometric features and to have enough points for the prediction model. The upper bound reflects a practical memory constraint of our processing setup rather than a requirement of the method. This gives the surface normals-augmented point cloud $\mathcal{P}=\{(\mathbf{p}_i,\mathbf{n}_i)\}_{i=1}^{N}$. Interior and cavity points are removed using hidden-point removal~\cite{b53aee6592b74f5e8a75dba86140193c} from 24 virtual viewpoints spaced at $45^\circ$ intervals at $z \in \{0,\, 0.75,\, 1.5\}\, h_{\mathrm{obj}}$, where $h_{\mathrm{obj}}$ is the object's bounding-box height.

To keep only motion-inducing contacts in the surface point cloud, we discard contacts whose displacement at the contact location is below $d_{\min}=1\mathrm{cm}$. Using the contact-point displacement, rather than the object-center displacement, preserves contacts that mainly induce in-place rotation. Below this threshold, the rotation estimate is dominated by simulation noise. Since only retained contacts are projected onto the object surface, the displacement threshold also determines which points are labeled as motion-inducing contacts in \datasetname{}. Contacts that do not produce measurable object motion are therefore excluded from the contact masks and motion annotations.  We also apply a $K$-nearest-neighbor density filter with $K=15$ and remove the 1\% most isolated contacts for each body part. This prevents an isolated contact from activating a cluster of object points away from the main motion-induced contact region, where the resulting labels would rest on a single contact rather than multiple contacts in a consistently observed contact region. Each remaining contact is assigned to its nearest surface point within
$r_a=2.5\mathrm{cm}$. The contact is also propagated to nearby points whose surface normals differ by less than
$\theta_{\max}=30^\circ$, filling small gaps between discrete contacts without spreading labels across thin surfaces.

For each body-part class, contacted surface points within $r_\ell=3\mathrm{cm}$ are grouped together. Groups containing fewer than 12 points are removed, which deletes small isolated regions. Contacts rejected by the density filter are then recovered if they lie within $r_a$ of a contacted point.

These steps define the motion-inducing contact masks $\mathcal{M}=\{\mathbf{m}_c\}_{c\in\mathcal{C}}$. For every positive point and body-part pair, we compute the corresponding motion annotation
\begin{equation}
\boldsymbol{\phi}_{i,c} = \{\Delta\mathbf{t}_{i,c},\mathbf{a}_{i,c}\}.
\end{equation}
The translation and rotation-axis directions are obtained by averaging the motions of all raw contacts assigned to that point and body part. Only the direction is kept, and the resulting vectors are normalized to unit length.

Finally, the motions are smoothed with an edge-preserving bilateral filter~\cite{fleishman_bilateral,Tomasi_bilateral}. This reduces noise while keeping changes around sharp geometric regions of the surface. The resulting processed object point cloud is $\mathcal{O}_{\mathcal D}=(\mathcal{P},\mathcal{M},\boldsymbol{\Phi})$, used in the dataset evaluation and in the benchmark.

\subsection{Dataset Scope and Limitations}
\datasetname{} only considers rigid objects placed on the ground. Thus, the motions describe rigid-body responses to contacts and do not capture coordinated interactions. Motion-inducing contactability depends on object placement, so the annotations may change if the same object is placed on top of other surfaces. The generated contacts are mostly pushes, since the robots are generally driven toward the object. Pulling is less represented and grasping is not included. Finally, the current object set is limited to six categories and requires manual object preparation for simulation.

\begin{figure*}[t]
    \centering
    \includegraphics[width=1\linewidth]{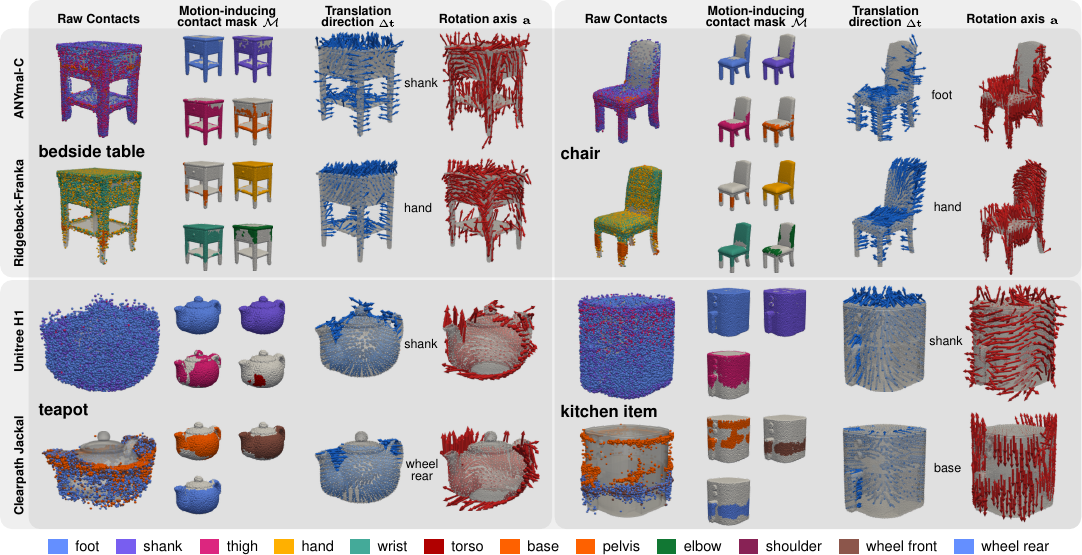}
    \caption{\datasetname{} contains raw contact information gathered in simulation, and several object surface annotations: \emph{per-body-part} motion-inducing contact masks $\mathcal{M}$, translation
directions $\Delta\mathbf{t}$, and rotation-axis directions $\mathbf{a}$, aggregated from
nearby raw contacts.}
    \label{fig:dataset annotations}
    \vspace{-4.5ex}
\end{figure*}

%% file: 04_dataset_eval.tex
\section{\datasetname{} Evaluation}\label{sec:dataset_eval}

We evaluate \datasetname{} qualitatively and quantitatively. The goal is to check that processed motion-inducing contact masks are consistent with the raw contacts, while producing spatially coherent annotations. \cref{fig:dataset annotations} shows a representative set of object-robot pairs. The raw contacts show clear embodiment-dependent differences: on the bedside table and chair, ANYmal-C mainly contacts lower parts of the objects, while Ridgeback-Franka reaches higher regions using its arm. Similarly, on the teapot and kitchen item, Unitree H1 and Jackal have distinct contact patterns.

After constructing the annotated object point clouds, the masks $\mathcal{M}$ keep the motion-inducing contact regions while removing sparse contacts. As shown in \cref{tab:dataset_stats} and \cref{fig:dataset annotations}, positive mask points are concentrated in a small number of connected clusters, with $64\%$ of masks having just one cluster. Objects with more intricate geometries, \eg~chairs or lamps, drive this number up. To assess how clean the mask boundaries are, we look for negative points that lie within $3\,\mathrm{cm}$ of a positive region. We call such a point \emph{enclosed} if most of its neighbors are positive, as this indicates a small hole inside the contact region. Across the dataset, we find 5.80 enclosed negatives per 100 positive points.

We evaluate the smoothness of the motion annotations $\boldsymbol{\Phi}$ by comparing each translation and rotation-axis vector with the average direction of its neighboring vectors. We only compare points whose surface normals differ by less than $30^\circ$, avoiding measurements across sharp edges or thin surfaces. The mean local deviation is only $1.95^\circ$ for translation and $3.46^\circ$ for rotation, while only $0.29\%$ and $1.61\%$ of neighboring pairs differ by more than $30^\circ$, respectively. This shows that nearby contacts generally produce consistent motion annotations, while still allowing the motion direction to change with contact location and object geometry.

\begin{table}[t]
\scriptsize
\centering
\begin{tabular}{lr}
\toprule
\textbf{Statistic} & \textbf{Value} \\
\midrule
Non-empty masks $\mathbf{m}_c$, $\lvert\mathbf{m}_c\rvert\geq1$ & 6177 \\
Fraction of positive object points per mask [\%] (mean) & 48.8\\
Connected positive point clusters (mean / median) & 2.26 / 1 \\
Masks with a single connected cluster [\%]  & 64.0 \\
Enclosed negatives per $100$ positives & 5.80 \\
Enclosed fraction of border points [\%]     & 29.0 \\
\midrule
Mean neighbor deviation (direction / rotation axis) [$^\circ$] & 1.95 / 3.46 \\
Discontinuous neighbor pairs (direction / rotation axis) [\%] & 0.29 / 1.61 \\
\bottomrule
\end{tabular}
\caption{Aggregate statistics over positive contact regions across all robots and body parts. Mask metrics use non-empty contact masks only.}
\label{tab:dataset_stats}
\vspace{-1ex}
\end{table}

%% file: 05_benchmark.tex
\section{Experimental Benchmark}\label{sec:model}
We introduce a benchmark to predict embodiment-conditioned motion-inducing object contactability. We define the task and the baselines in \cref{subsec:formulation,subsec:baselines}, and analyze their performance in \cref{subsec:model_performance}.

\subsection{Problem Formulation}\label{subsec:formulation}
Using the notation from~\cref{sec:task_definition}, we first normalize the input object point cloud $\mathcal{P}$ to the unit sphere, giving $\tilde{\mathcal{P}}$. The benchmark takes $\tilde{\mathcal{P}}$ as input together with its metric scale $s$ and its embodiment description $\mathcal{D}$. Each model predicts:
\begin{equation}
(\hat{\mathcal{M}},\hat{\mathcal{Z}},\hat{\boldsymbol{\Phi}}) = f_\theta(\tilde{\mathcal{P}},s,\mathcal{D}),
\label{eq:benchmark_formulation}
\end{equation}
where $\hat{\mathcal{M}}\in[0,1]^{N\times |\mathcal{C}|}$ contains the predicted per-body-part motion-inducing contact masks, $\hat{\mathcal{Z}}\in\mathbb{R}^{N\times(|\mathcal{C}|+1)}$ the dominant body-part classification logits, and $\hat{\boldsymbol{\Phi}}\in\mathbb{R}^{N\times |\mathcal{C}|\times 6}$ the predicted object translation and rotation-axis directions.

\subsection{Baseline Architectures}\label{subsec:baselines}
\begin{figure}[t]
    \centering
    \includegraphics[width=.95\linewidth]{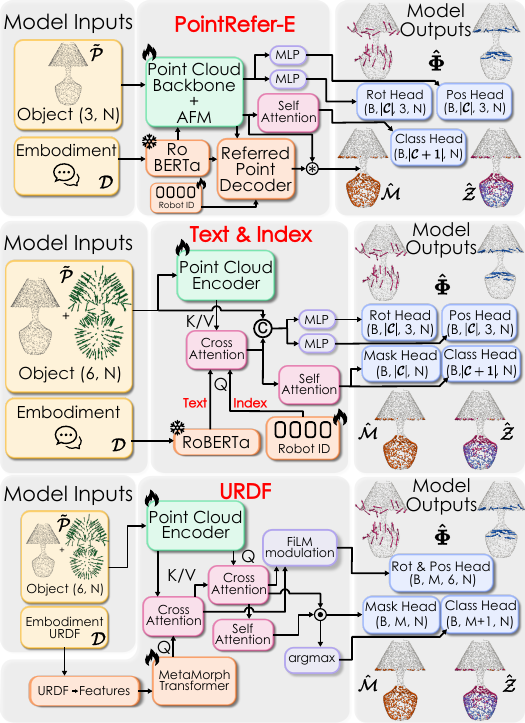}
    \caption{Architectures of the evaluated baselines. \emph{Text} and \emph{Index} are combined into one figure as they share most of their architectures.}
    \label{fig:architecture}
    \vspace{-1ex}
\end{figure}

We evaluate four baselines, shown in~\cref{fig:architecture}: 
\begin{itemize}
    \item \emph{PointRefer-E}: an adaptation of PointRefer~\cite{li_laso_2024}, the closest method to our formulation.
    \item \emph{Text}, \emph{Index} and \emph{URDF}: three similar PointNet++~\cite{qi_pointnet_2017} based architectures differing in how the embodiment is used as a conditioning signal.
\end{itemize}

\subsubsection{PointRefer-E}
PointRefer~\cite{li_laso_2024} segments an affordance region on an object point cloud given a free-form task question. It encodes the question with a pretrained RoBERTa~\cite{liu_roberta_2019} language encoder and combines the text features with multi-scale point cloud features through its \afm. PointRefer's decoder generates several candidate affordance masks from the language-conditioned queries and combines them into a single final mask.

We adapt PointRefer to our embodiment-conditioned formulation. Instead of an affordance question, the language input is the natural-language description of the embodiment. The original decoder produces one final mask, while our setting requires one motion-inducing contact mask for each of the $\mathcal{C}$ shared body-part classes. Therefore, we replace the original language queries with $|\mathcal{C}|$ learned body-part queries and remove the final pooling operation, so that each query predicts one body-part $c$ motion-inducing contact mask $\hat{\mathbf{m}}_c \in \hat{\mathcal{M}}$. PointRefer's original \afm~mechanism is unchanged. 

PointRefer only predicts affordance masks, so we add the body-part classification and contact motion heads. These heads use the decoded point features as input and predict $\hat{\mathcal{Z}}$ and $\hat{\boldsymbol{\Phi}}$. We also increase the maximum text length from 40 to 48 tokens to fit the robot description length and mask padded tokens during attention~\cite{Vaswani2017AttentionIA}. Following the original method, we do not feed surface normals to the input.

\subsubsection{Proposed Baselines} 
Our three proposed baselines use a PointNet++ encoder-decoder backbone~\cite{qi_pointnet_2017} over the object point cloud. Since the input point cloud $\tilde{\mathcal{P}}$ is normalized to the unit sphere and scale is important for contactability, we feed the object's metric scale $s$ to the encoder bottleneck. 

\mypar{\emph{Text} and \emph{Index}} The Text and Index baselines share the same architecture and differ only in how the robot embodiment $\mathcal{D}$ is represented. The Text baseline uses a natural-language description of the robot, encoded with a frozen RoBERTa~\cite{liu_roberta_2019} language encoder. The Index baseline instead uses a learned embedding for each robot. For both models, the embodiment features are fused with point features using Cross Attention~\cite{Vaswani2017AttentionIA}, and then passed to separate heads that predict the motion-inducing contact masks $\hat{\mathcal{M}}$, dominant body-part $\hat{\mathcal{Z}}$, and contact-induced motion $\hat{\boldsymbol{\Phi}}$. For the induced motion, we additionally feed the original point coordinates and surface normals to the decoder, since the local surface geometry helps predict the motion direction. The motion heads consist of a \mlp~and a regression head followed by normalization.

\mypar{\emph{URDF}} The \urdf~baseline uses the robot's kinematic structure (\urdf) instead of a text description or robot identity. We encode the \urdf~with a transformer similar to MetaMorph's~\cite{gupta_metamorph_2022}, producing one feature token for each robot body part. Each token combines information from a link, its parent joint, and the link pose in the robot's configuration. These tokens are fused with the point cloud features through Cross Attention. Motion-inducing contact masks $\hat{\mathcal{M}}$ are predicted directly for each robot body part by comparing its token with the point features. The body part with the highest score at each point denotes the classification prediction $\hat{\mathcal{Z}}$. Contact translation/rotation $\hat{\boldsymbol{\Phi}}$ are predicted by a shared head whose input features are first modulated by the corresponding body-part token using FiLM~\cite{Perez2018FiLM}. 

Unlike the Text and Index baselines, the URDF model predicts $M$ individual robot link motion-inducing contactability masks, with $M$ depending on the number of robot links an embodiment contains. For evaluation, we map its link predictions back to the common body parts $\mathcal{C}$. If $\mathcal{T}_c$ is the set of robot links assigned to class $c$, the class contact score at point $\mathbf{p}_i$ is taken as the maximum score among those links,
\begin{equation}
\hat{m}_c(i)=\max_{t\in\mathcal{T}_c}\hat{m}_t(i).
\end{equation}
The dominant body-part class logit is analogously computed, 
\begin{equation}
\hat{z}_c(i)=\max_{t\in\mathcal{T}_c}\hat{z}_t(i).
\end{equation}
The motion prediction is taken from the link with the highest contact score,
\begin{equation}
t^\star=\arg\max_{t\in\mathcal{T}_c}\hat{m}_t(i),
\qquad
\hat{\boldsymbol{\phi}}_{i, c}=
\hat{\boldsymbol{\phi}}_{i, t^\star}.
\end{equation}
This mapping allows all baselines to be compared using the same body-part labels $\mathcal{C}$, despite URDF being supervised using an unmerged body-part version of the dataset.

\subsubsection{Training Loss} All baselines are trained for 80 epochs with the same multi-objective loss
\begin{align}
    &\mathcal{L} = \lambda_{m}\mathcal{L}_{m} + \alpha(e)\big(\lambda_{z}\mathcal{L}_{z} + \lambda_{\Delta t}\mathcal{L}_{\Delta\mathbf{t}} + \lambda_{a}\mathcal{L}_{\mathbf{a}}\big), \label{eq:loss_main} \\
    &\mathcal{L}_m = 0.5\mathcal{L}_{\mathrm{focal}} + 0.5\mathcal{L}_{\mathrm{IoU}}, \label{eq:loss_m} \\
    &\mathcal{L}_{\Delta\mathbf{t}}(\hat{\mathbf{v}},\mathbf{v}) = \mathcal{L}_{\mathbf{a}}(\hat{\mathbf{v}},\mathbf{v}) = 1- \frac{\hat{\mathbf{v}}^\top\mathbf{v}}{\|\hat{\mathbf{v}}\|_2\|\mathbf{v}\|_2 +\epsilon}. \label{eq:cosine_loss}
\end{align}
Contact masks $\hat{\mathcal{M}}$ are supervised with \cref{eq:loss_m}, using focal loss~\cite{Lin2017FocalLF} ($\gamma = 2.0$, $\alpha = 0.25$) and soft \iou{} loss. Focal loss helps with imbalance between contactable and non-contactable points, while soft \iou~supervises the contact areas with the ground truth. The dominant body-part labels $\hat{\mathcal{Z}}$ are trained with a multi-class cross-entropy loss $\mathcal{L}_z$. We weight the classes inversely by their frequency to reduce the effect of class imbalance. The predicted translation direction $\Delta\hat{\mathbf{t}}_{i,c}$ and rotation axis
$\hat{\mathbf{a}}_{i,c}$ of point-body pairs are trained with the cosine loss of \cref{eq:cosine_loss}, with $\epsilon = 10^{-8}$ for numerical stability. The motion losses are only applied to points where ground truth mask $\mathbf{m}_c(i)=1$.

To let the model learn contact locations before predicting body-part classes and induced motions, we gradually introduce the latter losses using the weight
\begin{equation}
\alpha(e) = \min\left(1, \max\left(0, \left(e-e_0\right)/W\right)\right)
\label{eq:curriculum}
\end{equation}
which starts increasing at epoch $e_0=20$ and reaches $1$ after $W=10$ epochs. We set $\lambda_{m}=3$, $\lambda_{z}=1.2$, $\lambda_{\Delta t}=1.5$, and $\lambda_{a}=3.0$. Further implementation details will be provided in the repository upon possible acceptance.

\begin{figure*}
    \centering
    \includegraphics[width=1\linewidth]{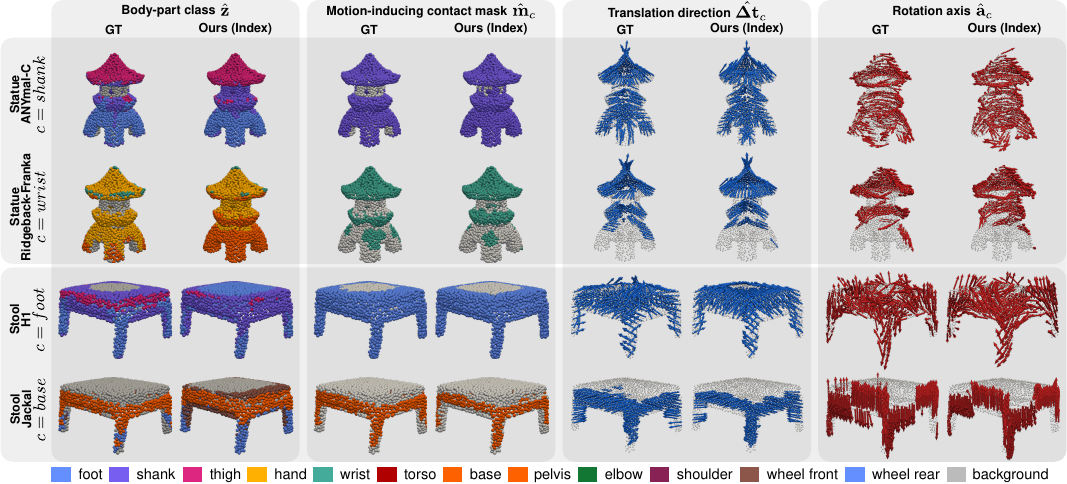}
    \caption{Qualitative predictions of the Index baseline against ground truth. We show the dominant body-part class $\hat z_i$, per-body-part motion-inducing contact mask $\hat m_c$, translation direction $\Delta\hat{\mathbf{t}}_{i,c}$, and rotation axis $\hat{\mathbf{a} _{i,c}}$.}
    \vspace{-4.5ex}
    \label{fig:model_qualitative}
\end{figure*}

\begin{table}[t]
\setlength{\tabcolsep}{3pt}
\scriptsize
\centering
\begin{tabular}{l|ccccc}
\toprule
Baseline & IoU $\uparrow$ & FPR $\downarrow$ & Acc. $\uparrow$ & Trans. Err. ($^\circ$) $\downarrow$ & Rot. Err. ($^\circ$) $\downarrow$ \\
\midrule
PR-E~\cite{li_laso_2024}                & 0.625 & 0.034 & \textbf{0.710} & 28.37 & 43.52 \\
Text         & 0.625 & 0.035 & 0.636 & 25.12 & 43.50 \\
Index        & \textbf{0.650} & 0.028 & 0.657 & \textbf{25.01} & \textbf{42.28} \\
URDF               & 0.612 & \textbf{0.027} & 0.679 & 27.26 & 44.37 \\
\midrule
Object only & 0.539 & 0.190 & 0.241 & 26.64 & 43.43 \\
\bottomrule
\end{tabular}
\caption{Baselines performance on the \datasetname{} test split (236 samples, 59 objects). Best per column in \textbf{bold}.}
\vspace{-1ex}
\label{tab:baselines}
\end{table}

\subsection{Baselines Evaluation}\label{subsec:model_performance}
The baselines are trained on our \datasetname{} dataset and evaluated on a 15\% test split (59 unseen objects totaling 236 samples). We report five metrics on the test split: 
\begin{itemize}
    \item Mask \iou~(\iou): the \iou~between the predicted and ground-truth per-class motion-inducing contact masks, computed for non-empty ground truth masks only. 
    \item \fpr: the false positive points divided by all ground-truth negative points.
    \item Class accuracy (Acc.): the fraction of object points assigned their ground-truth body-part class.
    \item Translation-direction error (Trans. Err.): the mean angle error between the predicted and ground-truth translation direction at ground-truth mask points.
    \item Rotation error (Rot. Err.): the mean angle error between the predicted and ground-truth rotation-axis at ground-truth mask points.
\end{itemize}

All metrics are averaged over the entire test split; per-embodiment as well as per-object-class results will be made available in the dataset repository upon possible acceptance.

\cref{tab:baselines} shows that the Index baseline performs best overall. For the body-part class prediction $\hat{z}_c$, the adapted PointRefer-E outperforms the other baselines. Qualitatively, in \cref{fig:model_qualitative}, we see predictions of the Index baseline for our different embodiments. Contact class confusion is small and contained within the embodiment's own body parts (\ie~the model never predicts $\hat{z}_{i,c}=\text{``foot''}$ for a wheeled robot). 

Along with the baselines, we train an Object-only version of the Text/Index models by removing embodiment conditioning (Cross Attention). Without the embodiment conditioning, the model tends to predict positive regions for multiple body parts at once, increasing \fpr~and reducing \iou, since body-part masks from different robots compete on the same object. The class head is affected most, as the model favors labels shared across embodiments (``base'' and ``foot'') and never predicts embodiment-specific parts. In contrast, angular rotation errors remain similar, suggesting that motion direction is less sensitive to embodiment than the contact regions. Separate robot-specific models would avoid this competition, but would scale with the number of robots. Instead, embodiment conditioning keeps a shared model, so contact patterns that are common across robots can be jointly learned.

%% file: 06_conclusions.tex
\section{Conclusions}
\label{sec:conclusions}

We propose \datasetname{}, a synthetic dataset for embodiment-conditioned motion-inducing object contactability, generated through large-scale robot-object interaction simulation in Isaac Sim. The dataset captures which object surface regions can be contacted by four different robot embodiments and body parts, together with the induced object translation and rotation, and provides both raw contacts and processed per-point annotations. We establish a benchmark for predicting these embodiment-conditioned motion-inducing contact maps from object geometry and robot embodiment, comparing multiple architectures and embodiment representations. Our results show that embodiment-specific motion-inducing contact patterns can be learned from our dataset. Future work may extend the dataset to richer interactions such as grasping, increase the number of object categories, and collect contacts across more object placements and robots.